\documentclass{article} 
\usepackage{iclr2027_conference,times}

\usepackage{amsmath,amsfonts,bm}

\def\eqref#1{equation~\ref{#1}}

\def\1{\bm{1}}

\DeclareMathAlphabet{\mathsfit}{\encodingdefault}{\sfdefault}{m}{sl}
\SetMathAlphabet{\mathsfit}{bold}{\encodingdefault}{\sfdefault}{bx}{n}

\usepackage{hyperref}
\usepackage{url}
\usepackage{graphicx}
\usepackage{algorithm}
\usepackage{algpseudocode}
\usepackage{multirow}
\usepackage{booktabs} 
\usepackage{amsmath}
\usepackage{caption}

\usepackage{subcaption}

\title{One Image, Parallel Decisions: Structured Querying for Zero-Shot Multi-Label Recognition}

\author{
Xiaowen Yan$^{1}$, Xiaohui Zhong$^{1}$, Jiangnan Li$^{1}$,
Kangrui Ren$^{2}$, \\
Linqing Huang$^{3}$, Min Gan$^{1}$, Jinfu Fan$^{1}$%
\thanks{Corresponding author: Jinfu Fan (fan\_jinfu@163.com).} \\
$^{1}$College of Computer Science and Technology, Qingdao University, China \\
$^{2}$Department of Control Science and Engineering, Tongji University, China \\
$^{3}$School of Electronic Information and Electrical Engineering, \\
Shanghai Jiao Tong University, China \\
\texttt{2019203437@qdu.edu.cn, fan\_jinfu@163.com}
}

\iclrfinalcopy
\begin{document}

\maketitle

\begin{abstract}
Generative multimodal large language models (MLLMs) combine visual understanding with language-conditioned reasoning, offering considerable potential for zero-shot multi-label recognition. However, their generative interface does not naturally provide scores for multiple non-exclusive categories: label generation may omit candidates, while independent class-wise querying repeatedly processes shared context. We propose Structured Parallel Querying (SPQ), an inference framework that organizes class-presence questions as isolated suffixes over a shared visual and instructional prefix. class-isolated attention and aligned positions preserve the context of standalone queries, enabling parallel Yes/No scoring without autoregressive answer generation. We systematically evaluate SPQ across MLLM families and scales, examining recognition performance, component interactions, computational scalability, and sensitivity to input resolution and answer verbalizers. Category-level and qualitative analyses reveal pronounced advantages on several categories associated with small objects, alongside backbone- and dataset-dependent limitations. We further investigate parameter-efficient fine-tuning using only seen-category supervision and evaluate its transfer to unseen categories. Together, these experiments establish SPQ as a practical interface for studying and exploiting the potential of generative MLLMs in zero-shot multi-label recognition.
\end{abstract}

\section{Introduction}

Zero-shot multi-label recognition aims to identify multiple non-exclusive categories in an image without labeled examples for the target categories. Contrastive vision--language models such as CLIP provide a natural foundation for this task. Through large-scale contrastive pretraining on image--text pairs, CLIP aligns visual and textual representations, allowing novel category names to be converted into text embeddings and directly scored against an image \citep{radford2021learning,jia2021scaling}. This interface has supported extensive research on zero-shot multi-label recognition, including prompt adaptation, positive--negative contexts, and label co-occurrence modeling \citep{sun2022dualcoop,ali2023clip,xie2026unlocking}.

\begin{figure}[t]
    \centering
    \includegraphics[width=\linewidth]{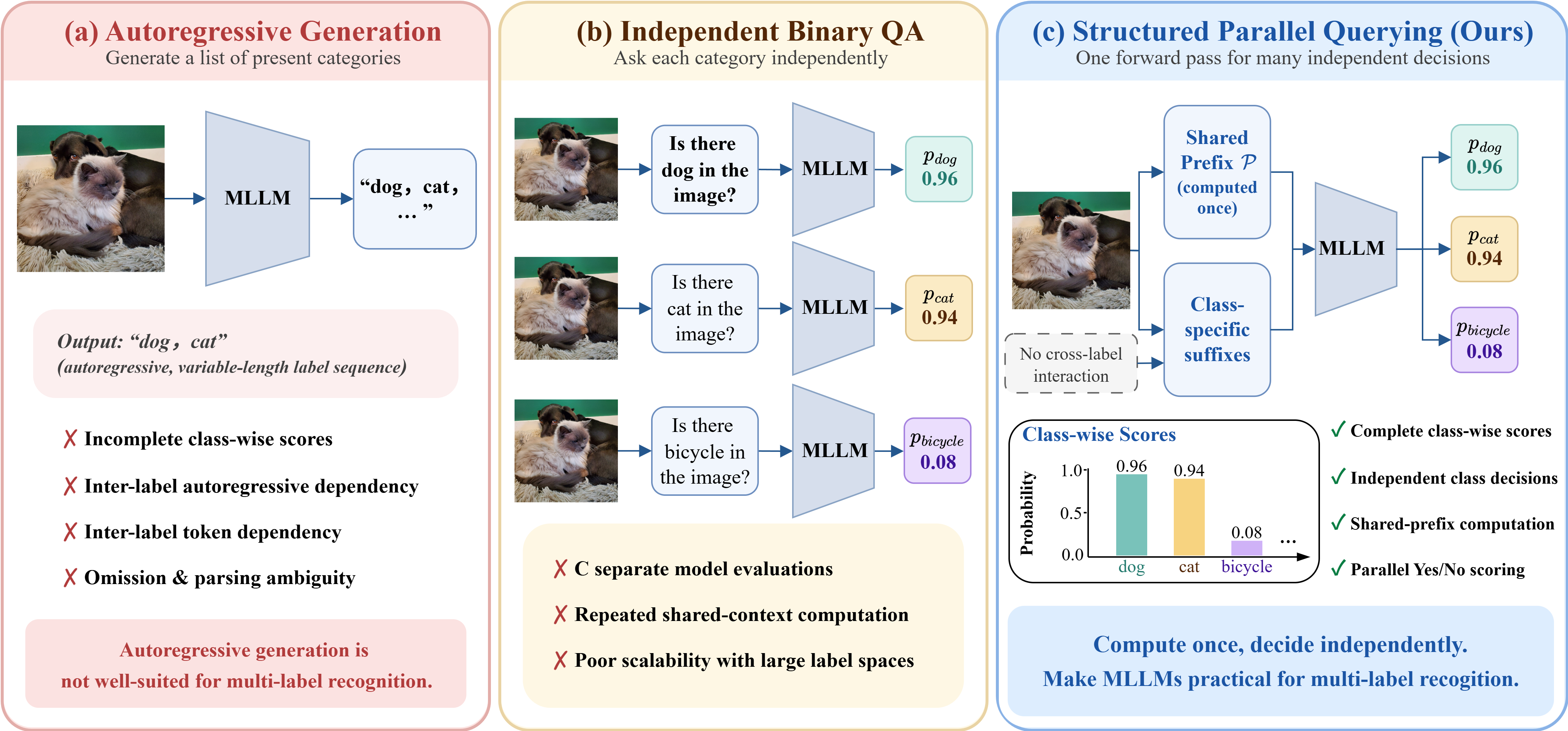}
    \caption{Structured Parallel Querying enables independent multi-label decisions through a shared visual prefix.}
    \label{fig:motivation}
\end{figure}

Multimodal large language models (MLLMs) offer a potentially richer foundation. By connecting visual encoders with language models trained or instruction-tuned on large-scale multimodal data, MLLMs can interpret open-vocabulary concepts, compositional descriptions, visual context, and language-conditioned questions \citep{li2023blip,liu2023visual,bai2023qwen,yao2025survey}. However, their generative interface does not naturally provide a complete vector of class-wise scores. As illustrated in Fig.~\ref{fig:motivation}, direct label generation produces a variable-length sequence that may omit candidate categories and requires textual parsing. Multi-token category names and previously generated labels also introduce autoregressive dependencies, making generated likelihoods difficult to interpret as independent multi-label confidence scores \citep{ma2025large}. Related MLLM-based recognition studies similarly report difficulties in obtaining consistent outputs and reliable confidence scores from open-ended generation \citep{wen2025gmcot,xuan2026zero}.

Asking one binary question per category provides a more direct scoring interface, but naive independent querying repeatedly processes the same visual and instructional context. Simply concatenating all questions is not sufficient either. Under standard causal attention, later queries can access earlier class queries, and their positional context changes with the query order. We propose \emph{Structured Parallel Querying} (SPQ), a general interface for applying generative MLLMs to zero-shot multi-label recognition. SPQ places the shared visual and instructional context in a common prefix and represents each candidate category as an independent suffix. A class-isolated attention mask allows each suffix to access the shared prefix and its own tokens while blocking attention between different suffixes. Aligned positional encodings match the context of standalone queries, and Yes/No next-token logits at the suffix decision positions are read out jointly to produce all class-wise scores in one forward pass.Our contributions are:

\begin{itemize}
    \item We identify the missing class-wise querying and scoring interface that limits the direct use of generative MLLMs for zero-shot multi-label recognition.
    \item We propose Structured Parallel Querying, which combines shared-prefix organization, class-isolated attention, aligned positions, and parallel Yes/No logit readout.
    \item We evaluate this interface across MLLM families and scales, studying recognition quality, component interactions, and computational scalability.
\end{itemize}

\section{Related Work}

\subsection{Zero-Shot Multi-Label Recognition}

Zero-shot multi-label recognition extends zero-shot learning from single-label prediction to the simultaneous recognition of multiple, potentially unseen categories. Early approaches transfer semantic information from seen to unseen categories through attributes, word embeddings, label embeddings, and visual--semantic mappings \citep{changpinyo2016synthesized, zhang2016fast, lee2018multi}. Other methods explicitly model label correlations or exploit semantic relations between categories to improve multi-label prediction \citep{fu2015transductive,lee2018multi,liu2024language}. 

Large-scale vision--language pretraining introduced a more direct route to zero-shot recognition. CLIP aligns image and text representations through contrastive learning, allowing arbitrary category descriptions to be used as classifier prototypes \citep{radford2021learning}. DualCoOp learns positive and negative textual contexts for each category \citep{sun2022dualcoop}, while CLIP-Decoder extracts multi-label predictions from CLIP-aligned representations\citep{ali2023clip}. Language-driven cross-modal classifiers improve the semantic representation of candidate labels \citep{liu2024language}, while recent training-free approaches improve CLIP-based multi-label recognition through local refinement, score prompting, and label co-occurrence modeling \citep{lin2024tagclip,miller2025sparc,xie2026unlocking}. Other work has investigated LLM-generated prompts and hierarchical textual structures for adapting CLIP to multi-label recognition \citep{yang2024data,wang2025language}. These methods primarily rely on a discriminative image--text similarity interface, where each candidate category can be assigned a score independently.

\subsection{MLLMs for Visual and Multi-Label Recognition}

MLLMs extend vision--language modeling by connecting visual encoders with large language models and adapting them to multimodal instruction-following tasks. BLIP-2 uses a lightweight query transformer to connect frozen visual and language models \citep{li2023blip}. LLaVA demonstrates that visual instruction tuning can turn a language model into a general visual assistant \citep{liu2023visual}. Qwen-VL and InternVL further improve visual resolution, grounding, and multimodal reasoning capabilities \citep{bai2023qwen,chen2024internvl}. 

Despite this potential, generative MLLMs remain less explored as general foundations for zero-shot multi-label recognition. Existing studies have investigated graph-augmented multimodal reasoning for multi-label zero-shot learning \citep{wen2025gmcot}, deterministic generation and candidate scoring for zero-shot human--object interaction recognition \citep{xuan2026zero}, and the behavior of autoregressive language models in multi-label prediction \citep{ma2025large}. These works demonstrate that MLLMs can provide useful visual and semantic knowledge, but they also reveal a mismatch between open-ended generation and multi-label scoring.  Our work focuses on establishing a general class-wise querying and scoring interface that exposes MLLM capabilities for zero-shot multi-label recognition.

\subsection{Structured and Parallel Inference}

A separate line of work studies how multiple candidate decisions or reasoning branches can share computation while remaining conditionally independent. Unified multiple-choice models use option-specific masks and position assignments to prevent different candidate options from influencing one another \citep{wang2023zero}. Parallel decoding methods construct isolated branches that reuse a shared non-parallel prefix and align the positions of parallel tokens \citep{yao2026parallel}. Other systems reuse or decompose computation over shared prefixes and distinct suffixes to improve structured or high-throughput inference \citep{juravsky2024hydragen,athiwaratkun2024bifurcated,gim2024prompt,zheng2024sglang,yao2025deft,zheng2026batchllm}.

These methods target text classification, reasoning, verification, or inference systems. SPQ instead combines shared-context computation with multimodal class-presence questions and parallel Yes/No scoring. Its contribution is a practical multi-label inference interface, rather than a new generic attention primitive.

\begin{figure}[t]
    \centering
    \includegraphics[width=\linewidth]{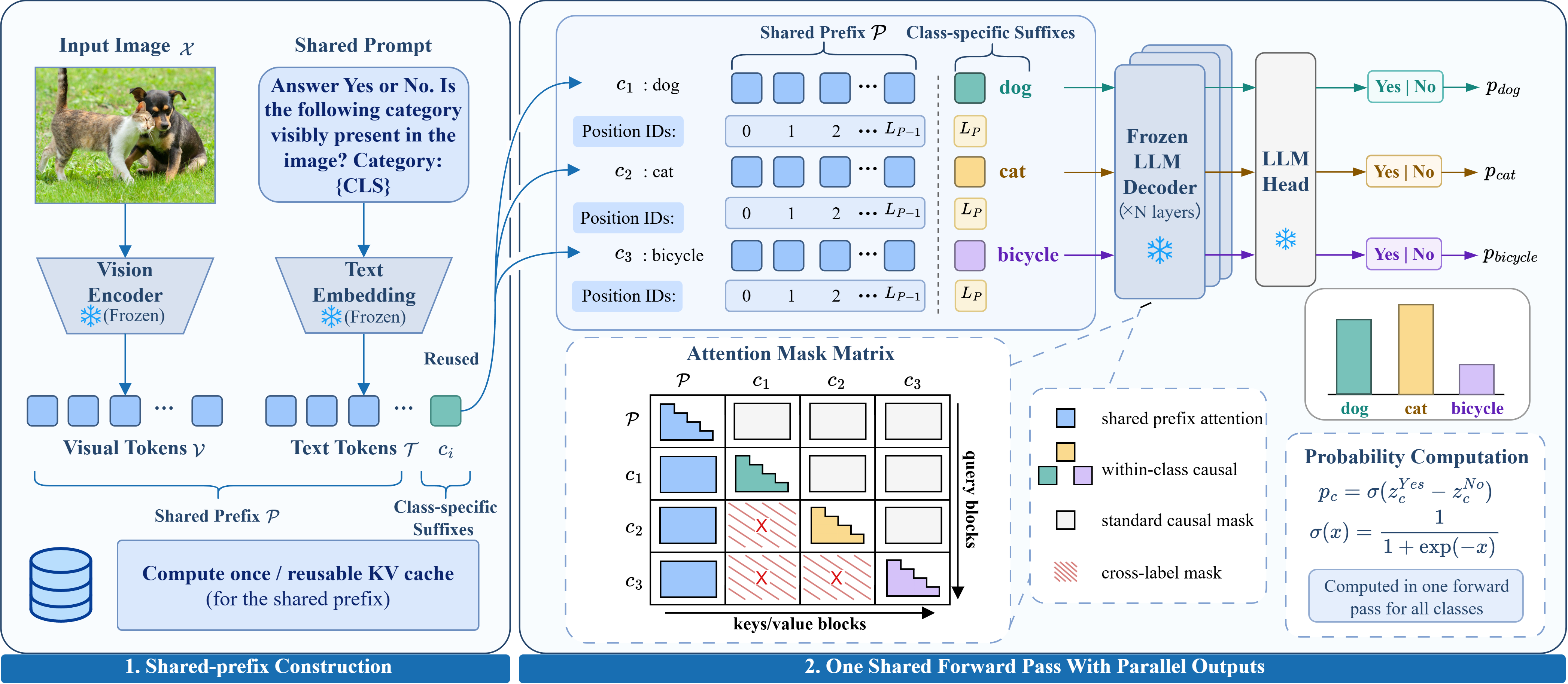}
     \captionsetup{skip=10pt}
    \caption{Model Architecture of Structured Parallel Querying.}
    \label{fig:architecture}
\end{figure}

\section{Method}
\label{sec:method}
\subsection{Problem Setup}

Let \(\mathcal{X}\) denote an input image and let
\(\mathcal{C}=\{c_i\}_{i=1}^{C}\) denote a set of \(C\) candidate
categories. The objective of zero-shot multi-label recognition is to
determine whether each candidate category is visibly present in
\(\mathcal{X}\), without training a category-specific classifier. The
desired output is a class-wise score vector
\[
\mathbf{p}(\mathcal{X})
=
[p_1(\mathcal{X}),\ldots,p_C(\mathcal{X})],
\]
where \(p_i(\mathcal{X})\) denotes the presence score of category
\(c_i\).

SPQ evaluates binary class-presence questions jointly while retaining the attention dependencies and positional context of standalone queries. Figure~\ref{fig:architecture} summarizes the construction.

\subsection{Structured Class-Presence Queries}

For each candidate category \(c_i\), we formulate recognition as a
binary class-presence question:
\[
\begin{gathered}
\texttt{Answer Yes or No.}\\
\texttt{Is the following category visibly present in the image?}\\
\texttt{Category: \{CLS\}},
\end{gathered}
\]
where \(\texttt{\{CLS\}}\) is replaced by the category name \(c_i\).
The instruction requests answers using the two tokens
\(\texttt{Yes}\) and \(\texttt{No}\), converting open-ended generation
into a well-defined binary decision while retaining the MLLM's visual
understanding and language-conditioned reasoning.

The category name is placed at the end of the query so that the image
and instruction can be shared by all candidate categories. The
category-specific tokens determine which class is being evaluated,
whereas the model does not need to generate a variable-length list of
labels. Therefore, every candidate category has an explicit decision
position and produces a directly comparable score.

Let \(\mathcal{V}(\mathcal{X})\) denote the visual tokens produced by
the vision encoder and let \(\mathcal{T}\) denote the tokens of the
shared instruction. We construct the shared prefix
\[
\mathcal{P}
=
[\mathcal{V}(\mathcal{X});\mathcal{T}].
\]
For category \(c_i\), let \(\mathcal{B}_i\) denote its complete
class-specific suffix. This suffix includes the category tokens and
any template tokens required by the corresponding MLLM to reach the
answer-prediction position, such as separators or an assistant-start
marker. The packed input is
\[
\mathcal{S}
=
[\mathcal{P};\mathcal{B}_1;\ldots;\mathcal{B}_C].
\]
Figure~\ref{fig:architecture} illustrates the decomposition into a
reusable shared prefix and class-specific suffixes.

\subsection{Class-Isolated Attention}

Simply concatenating all category suffixes is insufficient. Under the
standard causal attention pattern, tokens in an earlier suffix can be
attended to by tokens in later suffixes. Consequently, the probability
assigned to a later category may depend on which categories appeared
before it. Changing the order of the candidate categories can then
change the predicted scores, even though the image and candidate set
remain unchanged. Such order dependence contradicts the independent
decision structure of multi-label recognition.

We eliminate this dependency with a class-isolated attention mask. For
a query position \(q\) belonging to category block \(\mathcal{B}_i\),
the decoder may attend to the shared prefix and to preceding tokens
within the same block, but cannot attend to tokens from another
category block. Let \(M\) denote the attention mask, where
\(M_{qk}=0\) indicates an allowed connection and
\(M_{qk}=-\infty\) indicates a blocked connection. We define
\[
M_{qk}=
\begin{cases}
0, & q,k\in\mathcal{P},\ k\leq q,\\
0, & q\in\mathcal{B}_i,\ k\in\mathcal{P},\\
0, & q,k\in\mathcal{B}_i,\ k\leq q,\\
-\infty, & \text{otherwise}.
\end{cases}
\]

The first case preserves causal attention within the shared prefix. The second lets each suffix access the common visual and instructional evidence, and the third retains causal attention within that suffix. All remaining connections are blocked, including attention between different category suffixes. Consequently, a category score does not depend on the content or ordering of other suffixes when their native positional context is also preserved.

\subsection{Unified Position Assignment}

Packing the suffixes consecutively creates a positional discrepancy.
If the physical positions in the packed sequence were used directly,
the second and subsequent categories would receive different
positional contexts from the first category. Their scores could then
depend on their locations in the packed sequence rather than only on
their category content.

To remove this effect, we copy each suffix's native position identifiers from its standalone query. For one-dimensional positional encodings, this assigns each suffix the same starting position relative to the shared prefix. Let
\(L_{\mathcal{P}}=|\mathcal{P}|\) and
\(L_i=|\mathcal{B}_i|\). Regardless of its physical location in
\(\mathcal{S}\), the position identifiers of \(\mathcal{B}_i\) are
assigned as
\[
\operatorname{pos}(\mathcal{B}_i)
=
[L_{\mathcal{P}},L_{\mathcal{P}}+1,\ldots,
L_{\mathcal{P}}+L_i-1].
\]
Therefore, every category query starts immediately after the same
shared prefix from the perspective of positional encoding. For multidimensional positional encodings, we retain the original coordinate vectors. Combined with attention isolation, this preserves standalone-query positions and removes suffix-order dependence in the mathematical computation, up to implementation-level numerical differences.

\subsection{Parallel Yes/No Scoring}

As illustrated in Figure~\ref{fig:architecture}, SPQ uses the
MLLM's original decoder and language-model head to obtain
class-presence scores. For each category \(c_i\), let \(r_i\)
denote the final input-token position of its complete query
suffix \(\mathcal{B}_i\), immediately before the answer begins.
This suffix includes any answer-prefix tokens required by the
model's chat template. Under the MLLM's next-token prediction
mechanism, the representation at \(r_i\) is used to predict the
first answer token.

Let \(h_{r_i}\in\mathbb{R}^{d}\) be the final decoder
representation at this position, including the model's native
output normalization, where \(d\) is the hidden dimension.
The original language-model head projects this representation onto the token vocabulary as follows. 
\begin{equation}
\mathbf{z}_i
=
W_{\mathrm{LM}}h_{r_i}+b_{\mathrm{LM}},
\qquad
\mathbf{z}_i\in\mathbb{R}^{|\Omega|},
\label{eq:vocabulary_logits}
\end{equation}
where \(\Omega\) is the vocabulary,
\(W_{\mathrm{LM}}\in\mathbb{R}^{|\Omega|\times d}\) is the
output projection matrix, and \(b_{\mathrm{LM}}\) is its bias
(set to zero when absent in the original model).
Each entry of \(\mathbf{z}_i\) is an unnormalized score for
a possible next token.

Let \(v_{\mathrm{Yes}}\) and \(v_{\mathrm{No}}\) denote the
vocabulary indices of the single-token answers \texttt{Yes}
and \texttt{No}, respectively, as determined by the model's
tokenizer in the answer context. We then select the corresponding logits.
\begin{equation}
z_i^{\mathrm{Yes}}
=
\mathbf{z}_i[v_{\mathrm{Yes}}],
\qquad
z_i^{\mathrm{No}}
=
\mathbf{z}_i[v_{\mathrm{No}}].
\label{eq:yes_no_logits}
\end{equation}
These two values express the model's preference for an
affirmative or negative answer to the query for \(c_i\);
they are not themselves probabilities.

To obtain the class-presence score, we apply a two-way softmax to the selected logits as follows.
\begin{equation}
\begin{aligned}
p_i(\mathcal{X})
&=
\frac{\exp(z_i^{\mathrm{Yes}})}
{\exp(z_i^{\mathrm{Yes}})
+\exp(z_i^{\mathrm{No}})}
\\
&=
\frac{1}
{1+\exp\!\left[-\left(
z_i^{\mathrm{Yes}}-z_i^{\mathrm{No}}
\right)\right]}
=
\sigma\!\left(
z_i^{\mathrm{Yes}}-z_i^{\mathrm{No}}
\right),
\end{aligned}
\label{eq:presence_score}
\end{equation}
where \(\sigma(u)=1/(1+\exp(-u))\) is the sigmoid function.
Thus, \(p_i(\mathcal{X})\) is the probability assigned to
\texttt{Yes} after renormalizing the next-token distribution
over the two answers \(\{\texttt{Yes},\texttt{No}\}\).

The normalization is performed separately for each category,
rather than across categories, so multiple categories can
simultaneously receive high scores. Reading the logits at
all decision positions yields
\(\mathbf{p}(\mathcal{X})=
[p_1(\mathcal{X}),\ldots,p_C(\mathcal{X})]\)
in one structured forward pass, without generating answer
tokens or introducing an additional classification head.

The packed construction computes the shared prefix once and reads all suffix endpoints jointly.

\section{Experiments}
\label{sec:experiments}

\subsection{Datasets}
\label{sec:datasets}

We evaluate SPQ on four multi-label recognition benchmarks, 
PASCAL VOC2007, MS-COCO2014, NUS-WIDE, and OpenImages V4.
All experiments follow the zero-shot learning (ZSL) setting,
where predictions and evaluation are restricted to the unseen
category set, rather than the union of seen and unseen categories
used in generalized zero-shot learning.

For PASCAL VOC2007~\citep{everingham2010pascal}, we use a partition of 16 seen and 4 unseen categories and evaluate the four unseen categories on the
4,952 images in the official test set.
For MS-COCO2014, we adopt the 48-seen/17-unseen category partition
used in prior multi-label ZSL work and evaluate only the
17 unseen categories~\citep{ben2021semantic}.
For NUS-WIDE, we follow the established protocol that treats
925 tags as seen categories and the 81 human-annotated concepts
as unseen categories~\citep{huynh2020shared,ben2021semantic}.
For OpenImages V4, we use the 7,186-seen/400-unseen partition
and evaluate recognition over the 400 unseen
categories~\citep{huynh2020shared,ben2021semantic}.
These benchmarks cover unseen label spaces ranging from
4 to 400 categories, enabling evaluation of SPQ at different
query scales.

\subsection{Experimental Details}
\label{sec:experimental_details}

We instantiate SPQ with four MLLM configurations:
Qwen2.5-VL-3B, Qwen2.5-VL-7B, LLaVA-1.5-7B, and InternVL3.5-4B.
This selection covers three model families and multiple model
scales, allowing us to assess whether the proposed querying
interface generalizes across backbones.
In the main ZSL experiments, the pretrained model parameters
remain unchanged, and no task-specific training is performed.
Here, ``unseen'' refers to the benchmark category partition
and does not imply that the corresponding concepts were absent
from MLLM pretraining.

The main evaluation uses 224×224 inputs and the class-presence construction in Section~\ref{sec:method}. Supplementary prompt variants are documented in Appendix~\ref{app:reproducibility}. Efficiency comparisons with independent binary querying use the same backbone, prompt, and scoring rule.

We report mean average precision (mAP), computed by averaging
the average precision of individual unseen categories.
We additionally report precision, recall, and F1 at fixed
prediction budgets, denoted by P@$k$, R@$k$, and F1@$k$.
For each image, the $k$ highest-scoring unseen categories
are selected as predictions.
We use $k\in\{1,2\}$ for PASCAL VOC2007, $k\in\{3,5\}$ for
MS-COCO2014 and NUS-WIDE, and $k\in\{10,20\}$ for
OpenImages V4.
All metrics are evaluated against annotations restricted
to the corresponding unseen category set. Additional implementation details and the protocols for the
supplementary experiments are provided in Appendix~\ref{app:reproducibility}.

\begin{table*}[t]
\centering
\caption{Zero-shot multi-label recognition on four datasets.
All results are reported in percentages over unseen categories.}
\label{tab:main_results}

\setlength{\tabcolsep}{3pt}
\renewcommand{\arraystretch}{1.15}

\resizebox{\textwidth}{!}{%
\begin{tabular}{@{\hspace{4pt}}l*{14}{c}@{\hspace{4pt}}}


\specialrule{0.8pt}{0pt}{1.0pt}
\specialrule{0.4pt}{0pt}{3pt}

& \multicolumn{7}{c}{\textbf{VOC}}
& \multicolumn{7}{c}{\textbf{COCO}} \\
\cmidrule(lr){2-8}
\cmidrule(lr){9-15}

Method
& mAP & \multicolumn{3}{c}{Top-1}
      & \multicolumn{3}{c}{Top-2}
& mAP & \multicolumn{3}{c}{Top-3}
      & \multicolumn{3}{c}{Top-5} \\
\cmidrule(lr){3-5}
\cmidrule(lr){6-8}
\cmidrule(lr){10-12}
\cmidrule(lr){13-15}

& & P & R & F1 & P & R & F1
& & P & R & F1 & P & R & F1 \\
\midrule

CLIP (ViT-L/14)
& 82.43 & 32.89 & 89.40 & 48.09
& 17.93 & 97.47 & 30.29
& 73.36 & 32.27 & 80.18 & 46.02
& 20.89 & 86.52 & 33.66 \\

CLIP (ViT-B/16)
& 85.70 & 33.40 & 90.78 & 48.83
& 18.15 & 98.68 & 30.67
& 74.73 & 32.89 & 81.73 & 46.91
& 21.51 & 89.07 & 34.65 \\

CLIP (ViT-B/32)
& 81.63 & 32.71 & 88.91 & 47.83
& 18.08 & 98.30 & 30.55
& 69.55 & 32.38 & 80.46 & 46.18
& 21.10 & 87.38 & 33.99 \\

CLIP (RN50)
& 83.17 & 33.52 & 91.11 & 49.01
& 18.11 & 98.46 & 30.60
& 68.97 & 32.45 & 80.64 & 46.28
& 21.41 & 88.68 & 34.50 \\

TagCLIP (ViT-B/16)
& 91.30 & 34.55 & 93.90 & 50.51
& 18.34 & 99.72 & 30.99
& 84.89 & 34.44 & 85.58 & 49.12
& 22.56 & 93.44 & 36.35 \\

SPARC (ViT-B/16)
& 89.74 & 32.99 & 89.68 & 48.24
& 18.01 & 97.91 & 30.42
& 85.41 & 34.56 & 85.88 & 49.29
& 22.20 & 91.95 & 35.77 \\

\midrule

\textbf{SPQ} (Qwen2.5-VL-3B)
& \textbf{94.45}
& \underline{35.00}
& \underline{95.12}
& \underline{51.17}
& \underline{18.36}
& \underline{99.78}
& \underline{31.01}
& \underline{88.78}
& 37.74
& 93.78
& 53.82
& 23.48
& 97.24
& 37.83 \\

\textbf{SPQ} (Qwen2.5-VL-7B)
& \underline{93.26}
& 34.31
& 93.25
& 50.16
& 18.24
& 99.12
& 30.80
& \textbf{91.30}
& \textbf{38.82}
& \textbf{96.45}
& \textbf{55.36}
& \textbf{23.86}
& \textbf{98.79}
& \textbf{38.43} \\

\textbf{SPQ} (LLaVA-1.5-7B)
& 87.56
& \textbf{35.06}
& \textbf{95.28}
& \textbf{51.26}
& \textbf{18.40}
& \textbf{100.00}
& \textbf{31.08}
& 87.38
& \underline{38.31}
& \underline{95.18}
& \underline{54.63}
& \underline{23.77}
& \underline{98.42}
& \underline{38.29} \\

\textbf{SPQ} (InternVL3.5-4B)
& 91.30
& 34.35
& 93.36
& 50.22
& 18.22
& 99.01
& 30.77
& 82.54
& 36.68
& 91.14
& 52.31
& 23.15
& 95.87
& 37.30 \\


\midrule
\addlinespace[6pt]

& \multicolumn{7}{c}{\textbf{NUS-WIDE}}
& \multicolumn{7}{c}{\textbf{Openimages}} \\
\cmidrule(lr){2-8}
\cmidrule(lr){9-15}

Method
& mAP & \multicolumn{3}{c}{Top-3}
      & \multicolumn{3}{c}{Top-5}
& mAP & \multicolumn{3}{c}{Top-10}
      & \multicolumn{3}{c}{Top-20} \\
\cmidrule(lr){3-5}
\cmidrule(lr){6-8}
\cmidrule(lr){10-12}
\cmidrule(lr){13-15}

& & P & R & F1 & P & R & F1
& & P & R & F1 & P & R & F1 \\
\midrule

CLIP (ViT-L/14)
& 43.18 & 33.84 & 41.94 & 37.46
& 25.70 & 53.07 & 34.63
& \underline{72.74}
& 10.16
& 79.19
& 18.01
& \underline{5.98}
& \underline{93.21}
& \underline{11.24} \\

CLIP (ViT-B/16)
& 46.09 & 33.78 & 41.86 & 37.39
& 25.32 & 52.30 & 34.13
& 70.78
& 10.38
& 80.87
& 18.40
& \textbf{6.02}
& \textbf{93.86}
& \textbf{11.32} \\

CLIP (ViT-B/32)
& 43.62 & 34.18 & 42.36 & 37.83
& 25.66 & 53.00 & 34.58
& 69.22 & 9.69 & 75.48 & 17.17
& 5.79 & 90.21 & 10.88 \\

CLIP (RN50)
& 40.62 & 29.75 & 36.86 & 32.93
& 22.57 & 46.61 & 30.41
& 68.70 & 9.15 & 71.33 & 16.23
& 5.58 & 87.01 & 10.49 \\

TagCLIP (ViT-B/16)
& 43.07 & 32.46 & 40.23 & 35.93
& 24.28 & 50.15 & 32.72
& 69.95 & 7.21 & 56.21 & 12.78
& 4.60 & 71.69 & 8.64 \\

SPARC (ViT-B/16)
& \textbf{53.18}
& 28.28
& 35.04
& 31.30
& 22.54
& 46.55
& 30.37
& \textbf{74.18}
& 6.16
& 48.04
& 10.93
& 3.83
& 59.68
& 7.19 \\

\midrule

\textbf{SPQ} (Qwen2.5-VL-3B)
& 49.29
& \underline{48.33}
& \underline{59.89}
& \underline{53.49}
& \underline{36.35}
& \underline{75.06}
& \underline{48.98}
& 71.49
& \textbf{11.20}
& \textbf{87.28}
& \textbf{19.85}
& 5.91
& 92.02
& 11.10 \\

\textbf{SPQ} (Qwen2.5-VL-7B)
& \underline{50.75}
& \textbf{49.58}
& \textbf{61.44}
& \textbf{54.87}
& \textbf{37.21}
& \textbf{76.86}
& \textbf{50.15}
& \underline{73.23}
& \underline{10.89}
& \underline{84.82}
& \underline{19.30}
& 5.76
& 89.81
& 10.83 \\

\textbf{SPQ} (LLaVA-1.5-7B)
& 34.60
& 18.86
& 23.37
& 20.87
& 16.58
& 34.25
& 22.35
& 66.97
& 9.84
& 76.63
& 17.43
& 5.56
& 86.57
& 10.44 \\

\textbf{SPQ} (InternVL3.5-4B)
& 40.30
& 35.93
& 44.52
& 39.76
& 30.71
& 63.42
& 41.38
& 65.96
& 10.70
& 83.40
& 18.97
& 5.75
& 89.60
& 10.81 \\

\specialrule{0.4pt}{3pt}{1.0pt}
\specialrule{0.8pt}{0pt}{0pt}

\end{tabular}%
}

\end{table*}

\paragraph{Comparison with baseline methods.}
Table~\ref{tab:main_results} compares SPQ with vanilla CLIP and two training-free CLIP-based methods, TagCLIP~\citep{lin2024tagclip} and SPARC~\citep{miller2025sparc}. All baseline results are locally reproduced using the same benchmark splits and evaluation protocol as SPQ. All methods use frozen pretrained models without task-specific training. SPQ achieves the highest mAP on VOC and COCO: Qwen2.5-VL-3B reaches 94.45\% on VOC, exceeding TagCLIP by 3.15 percentage points, while Qwen2.5-VL-7B reaches 91.30\% on COCO, surpassing SPARC by 5.89 points. On COCO, all four SPQ backbones also outperform the CLIP-based baselines in both Top-3 and Top-5 F1, indicating that the benefits extend beyond a single
MLLM configuration.Results on NUS-WIDE and OpenImages reveal a more metric-dependent comparison. On NUS-WIDE, SPARC achieves the highest mAP of 53.18\%, compared with 50.75\% for SPQ with Qwen2.5-VL-7B. However, the latter achieves Top-3 and Top-5 F1 scores of 54.87\% and 50.15\%, exceeding the strongest CLIP-based baseline for each metric by 17.04 and 15.52 points, respectively. On OpenImages, SPQ with Qwen2.5-VL-7B reaches 73.23\% mAP, trailing SPARC by 0.95 points, whereas Qwen2.5-VL-3B achieves the highest Top-10 F1 of 19.85\%; CLIP retains the best Top-20 F1. These differences reflect the distinct evaluation axes: mAP measures image ranking within each class, whereas Top-$k$ metrics assess category selection within each image. Overall, SPQ demonstrates the potential of generative MLLMs for zero-shot multi-label recognition, while the variation across backbones and datasets indicates that their advantages are not universal.

\subsection{Component Ablation and Qualitative Analysis}

\begin{figure}[t]
    \centering
    \includegraphics[width=\linewidth]{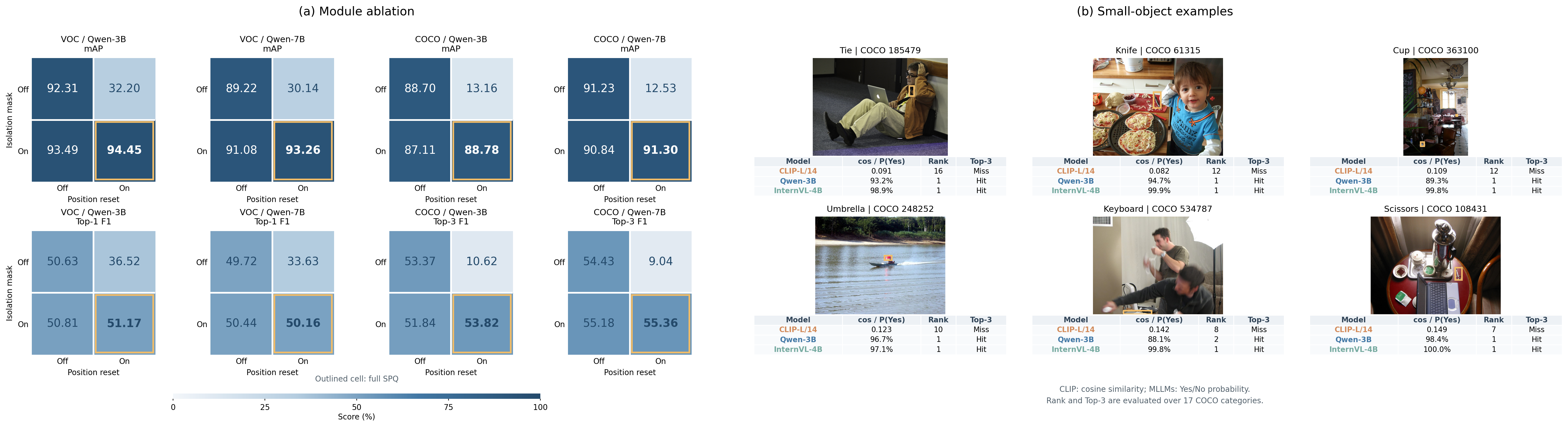}
    \captionsetup{skip=5pt}
    \caption{Module ablation and qualitative examples of small-object recognition.}
\label{fig:ablation_qualitative}
\end{figure}
\label{sec:ablation_qualitative}

\paragraph{Interaction between attention isolation and position alignment.}
Figure~\ref{fig:ablation_qualitative}(a) evaluates all four combinations of attention isolation and position resetting with Qwen-3B and Qwen-7B. Removing isolation while retaining position resetting causes severe degradation. COCO mAP drops from 88.78\%/91.30\% to 13.16\%/12.53\%, and Top-3 F1 falls from 53.82\%/55.36\% to 10.62\%/9.04\%. By contrast, retaining isolation without resetting positions yields substantially stronger results, although mAP remains below full SPQ in all four model--dataset settings. This asymmetry indicates that position resetting must be interpreted together with the attention structure. Suffix-local positions are reused under the assumption that different suffixes cannot attend to one another.

Removing both components largely recovers aggregate performance on COCO, reaching 88.70\% and 91.23\% mAP, but still yields lower Top-3 F1 than full SPQ. Full SPQ achieves the highest mAP in all four settings, although it does not maximize every F1 score. Similar aggregate accuracy after removing both components does not imply computational equivalence to standalone queries. Cross-suffix attention and packed positions change their original computation.

\paragraph{Qualitative recognition of small objects.}
Figure~\ref{fig:ablation_qualitative}(b) presents six COCO examples
with annotated small objects under matched $448\times448$
whole-image inputs. The highlighted categories fall outside
CLIP's top three predictions but appear within the top three
for both MLLMs. For example, the tie ranks sixteenth for CLIP
but first for both Qwen and InternVL, with Yes/No scores of
93.2\% and 98.9\%, respectively. Similar differences occur for
the distant umbrella and the scissors amid surrounding objects.
These cases illustrate how class-conditioned MLLM querying can
prioritize objects that receive low rankings under global
image--text similarity. Additional examples and selection
details are provided in Figure~\ref{fig:additional_qualitative}
and Appendix~\ref{app:reproducibility}.

\subsection{Inference Efficiency}

\begin{figure}[t]
    \centering
    \includegraphics[width=\linewidth]{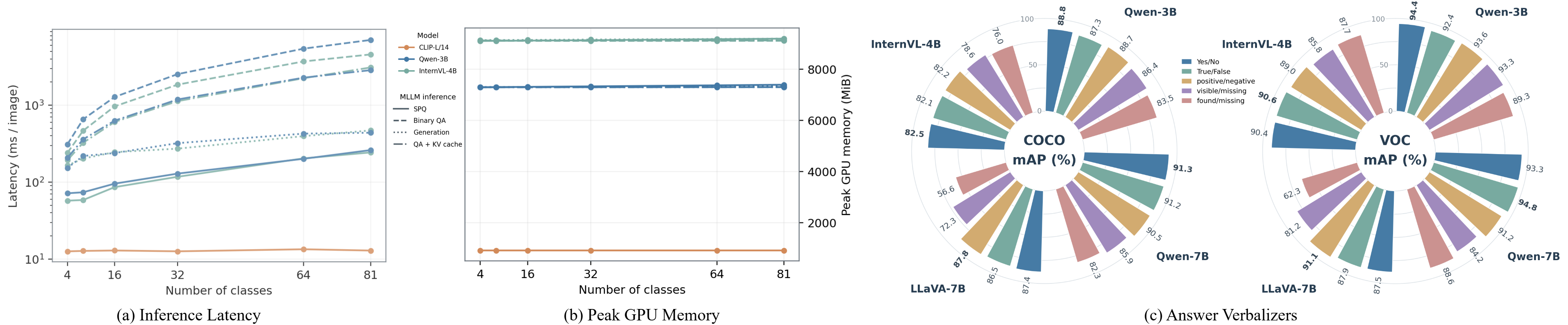}
    \captionsetup{skip=5pt}
    \caption{Inference Efficiency and Answer Verbalizer Ablation.}
    \label{fig:efficiency_verbalizer}
\end{figure}
We compare SPQ, independent binary querying, and candidate-list generation on Qwen-3B and InternVL-4B, with CLIP ViT-L/14 as a reference. Measurements use 16 fixed NUS images, 4--81 classes, $224\times224$ inputs, and three repetitions after warm-up on an A800. Timing boundaries, preprocessing, and caching policies are specified in Appendix~\ref{app:reproducibility}.

As shown in Figure~\ref{fig:efficiency_verbalizer}, SPQ scales substantially better than independent binary querying. At 81 classes, it reduces latency from 7,051 to 261 ms for Qwen and from 4,570 to 243 ms for InternVL, corresponding to $27.0\times$ and $18.8\times$ speedups, respectively. It is also $1.68\times$ and $1.93\times$ faster than candidate-list generation while providing a score for every candidate class. Total peak memory varies little across inference strategies within each backbone, although SPQ incurs additional memory as the candidate set grows. CLIP remains faster and more memory-efficient; SPQ therefore improves the practicality of MLLM-based recognition rather than eliminating its computational gap with contrastive models.

\subsection{Adaptation and Sensitivity Analyses}

\paragraph{Answer verbalizer ablation.}
We compare five answer pairs across four backbones on VOC and COCO, updating both prompt instructions and scoring tokens (Figure~\ref{fig:efficiency_verbalizer}). Yes/No leads in four of eight settings, while True/False and positive/negative each lead in two. Both pairs containing missing underperform Yes/No throughout; found/missing reduces LLaVA's COCO mAP from 87.45\% to 56.56\%. Thus, verbalizers are not interchangeable, consistent with prior findings in prompt-based classification~\citep{schick2021exploiting,gao2021making,zhao2021calibrate}. We retain Yes/No across settings rather than selecting pairs on the test set; additional results appear in Appendix~\ref{app:verbalizers}.

\paragraph{Transfer through seen-category adaptation.}

\begin{figure}[t]
    \centering
    \includegraphics[width=\linewidth]{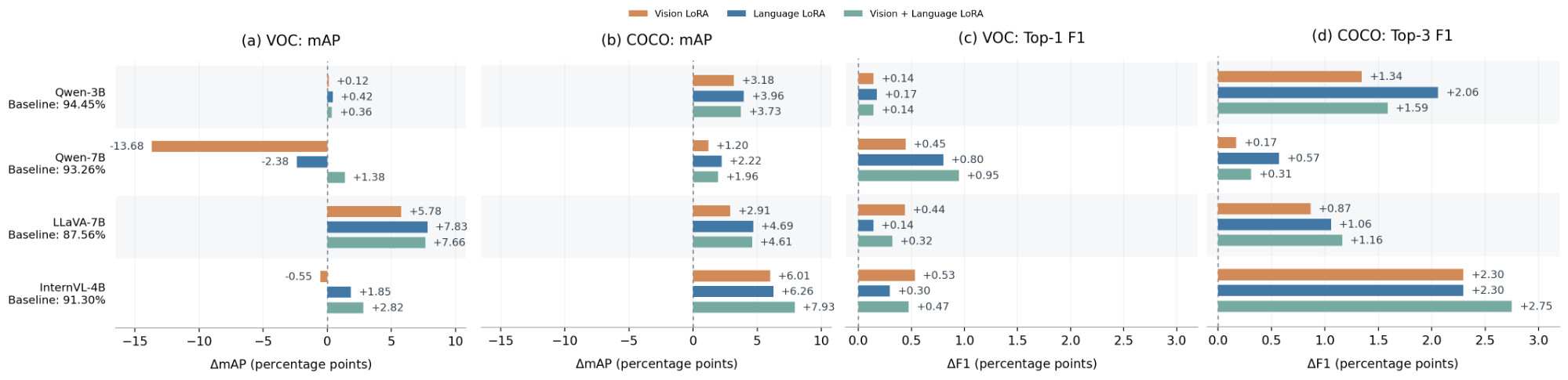}
    \captionsetup{skip=5pt}
    \caption{Effect of LoRA adaptation scope on VOC and COCO.}
    \label{fig:lora_ablation}
\end{figure}
For each
backbone and dataset, we train three LoRA~\citep{hu2021lora} variants:
vision-only, language-only, and joint vision--language adaptation. As shown in Figure~\ref{fig:lora_ablation}, all
three scopes improve COCO mAP and Top-3 F1. Language-only
adaptation achieves the highest mAP in five of eight
model--dataset settings, while joint adaptation leads in
the remaining three, including both InternVL settings. The effectiveness of language-only adaptation suggests that
improving the interpretation and readout of pretrained visual
features can benefit unseen-category recognition without
modifying the vision encoder. One possible explanation is that
freezing visual representations preserves their broad semantic
coverage, whereas visual adaptation may overfit to seen-category
supervision. The 13.68-point VOC mAP decrease under vision-only
adaptation of Qwen-7B is consistent with this possibility,
although it does not establish the mechanism. Overall, these
results show that SPQ supports further gains in zero-shot
transfer, with language-only adaptation offering a competitive,
but not universally optimal, choice. Full results are reported
in Appendix~\ref{app:adaptation_results}.

\begin{figure}[t]
    \centering
    \includegraphics[width=\linewidth]{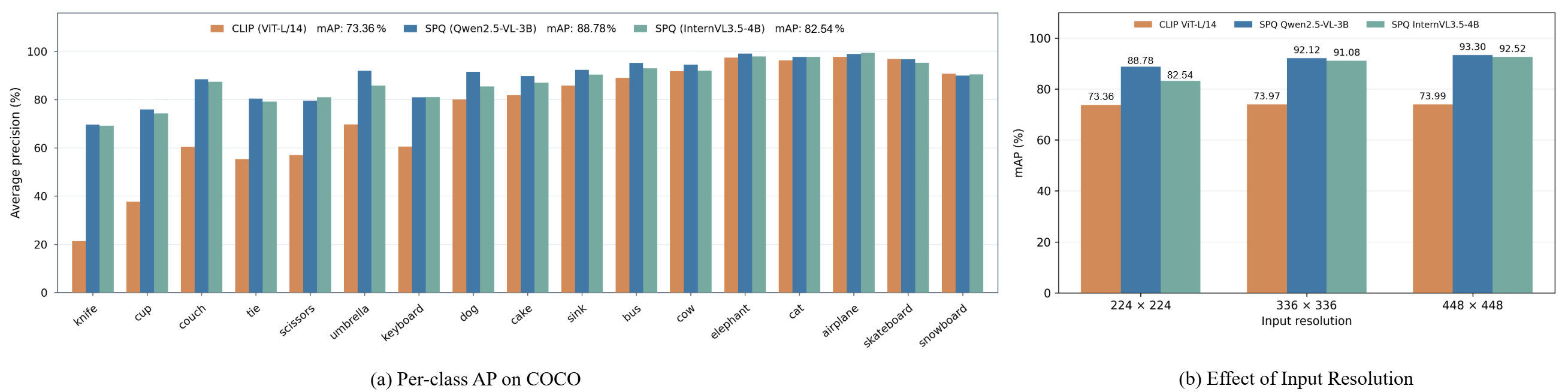}
    \captionsetup{skip=5pt}
    \caption{Per-class performance and input resolution on COCO.}
    \label{fig:class_resolution}
\end{figure}
\paragraph{Where does SPQ improve recognition?}
We examine per-class AP to identify where SPQ-based MLLMs
outperform CLIP. The three evaluated vision encoders use
$14\times14$ patches, and Figure~\ref{fig:class_resolution}(a)
shows pronounced gains on knife, cup, and scissors, categories
often associated with small image regions. In contrast, the
gaps are smaller on categories such as elephant and airplane.
Together with the qualitative examples, this pattern suggests
an advantage in recognizing less visually prominent objects.
A plausible explanation concerns the recognition interface:
global image--text contrastive alignment may favor dominant
scene content, whereas explicit class-presence queries can
direct MLLM predictions toward evidence for an individual
category. Category-level AP supports this interpretation but
does not isolate object size or training objective as its cause.

\paragraph{Does higher resolution close the gap?}
Figure~\ref{fig:class_resolution}(b) tests whether additional
input detail reduces this difference. Increasing resolution
from $224\times224$ to $448\times448$ raises Qwen mAP from
88.68\% to 93.30\% and InternVL from 83.14\% to 92.52\%,
whereas CLIP changes only from 73.64\% to 73.99\%.
Both MLLMs retain their advantage at every matched resolution,
and the category-level gaps persist in
Figure~\ref{fig:fu2}. Thus, lower input resolution alone does
not explain CLIP's weaker performance in these settings.
The results are consistent with differences in how the models
use object-level evidence, beyond the availability of additional
pixels. This comparison uses positional interpolation of the
same CLIP checkpoint; further per-class analysis appears in
Appendix~\ref{app:additional_results}.

\section{Conclusion}
SPQ provides a structured interface for zero-shot multi-label recognition with generative MLLMs. Shared context, isolated attention, aligned positions, and parallel Yes/No readout yield complete category scores without answer generation. Experiments demonstrate competitive recognition and substantial acceleration over sequential querying, while revealing backbone- and setting-dependent benefits. SPQ supports further adaptation and provides a practical basis for investigating MLLMs in multi-label recognition.

\bibliography{iclr2027_conference}

\begin{thebibliography}{37}
\providecommand{\natexlab}[1]{#1}
\providecommand{\url}[1]{\texttt{#1}}
\expandafter\ifx\csname urlstyle\endcsname\relax
  \providecommand{\doi}[1]{doi: #1}\else
  \providecommand{\doi}{doi: \begingroup \urlstyle{rm}\Url}\fi

\bibitem[Ali \& Khan(2023)Ali and Khan]{ali2023clip}
Muhammad Ali and Salman Khan.
\newblock Clip-decoder: Zeroshot multilabel classification using multimodal clip aligned representations.
\newblock In \emph{2023 IEEE/CVF International Conference on Computer Vision Workshops (ICCVW)}, pp.\  4677--4681. IEEE, 2023.

\bibitem[Athiwaratkun et~al.(2024)Athiwaratkun, Gonugondla, Gouda, Qian, Ding, Sun, Wang, Guo, Chen, Bhatia, et~al.]{athiwaratkun2024bifurcated}
Ben Athiwaratkun, Sujan~Kumar Gonugondla, Sanjay~Krishna Gouda, Haifeng Qian, Hantian Ding, Qing Sun, Jun Wang, Jiacheng Guo, Liangfu Chen, Parminder Bhatia, et~al.
\newblock Bifurcated attention for single-context large-batch sampling.
\newblock In \emph{Forty-first International Conference on Machine Learning}, 2024.

\bibitem[Bai et~al.(2023)Bai, Bai, Yang, Wang, Tan, Wang, Lin, Zhou, and Zhou]{bai2023qwen}
Jinze Bai, Shuai Bai, Shusheng Yang, Shijie Wang, Sinan Tan, Peng Wang, Junyang Lin, Chang Zhou, and Jingren Zhou.
\newblock Qwen-vl: A versatile vision-language model for understanding, localization.
\newblock \emph{Text Reading, and Beyond}, 2\penalty0 (1):\penalty0 1, 2023.

\bibitem[Ben-Cohen et~al.(2021)Ben-Cohen, Zamir, Ben-Baruch, Friedman, and Zelnik-Manor]{ben2021semantic}
Avi Ben-Cohen, Nadav Zamir, Emanuel Ben-Baruch, Itamar Friedman, and Lihi Zelnik-Manor.
\newblock Semantic diversity learning for zero-shot multi-label classification.
\newblock In \emph{Proceedings of the IEEE/CVF international conference on computer vision}, pp.\  640--650, 2021.

\bibitem[Changpinyo et~al.(2016)Changpinyo, Chao, Gong, and Sha]{changpinyo2016synthesized}
Soravit Changpinyo, Wei-Lun Chao, Boqing Gong, and Fei Sha.
\newblock Synthesized classifiers for zero-shot learning.
\newblock In \emph{Proceedings of the IEEE conference on computer vision and pattern recognition}, pp.\  5327--5336, 2016.

\bibitem[Chen et~al.(2024)Chen, Wu, Wang, Su, Chen, Xing, Zhong, Zhang, Zhu, Lu, et~al.]{chen2024internvl}
Zhe Chen, Jiannan Wu, Wenhai Wang, Weijie Su, Guo Chen, Sen Xing, Muyan Zhong, Qinglong Zhang, Xizhou Zhu, Lewei Lu, et~al.
\newblock Internvl: Scaling up vision foundation models and aligning for generic visual-linguistic tasks.
\newblock In \emph{Proceedings of the IEEE/CVF conference on computer vision and pattern recognition}, pp.\  24185--24198, 2024.

\bibitem[Everingham et~al.(2010)Everingham, Van~Gool, Williams, Winn, and Zisserman]{everingham2010pascal}
Mark Everingham, Luc Van~Gool, Christopher~KI Williams, John Winn, and Andrew Zisserman.
\newblock The pascal visual object classes (voc) challenge.
\newblock \emph{International journal of computer vision}, 88\penalty0 (2):\penalty0 303--338, 2010.

\bibitem[Fu et~al.(2015)Fu, Yang, Hospedales, Xiang, and Gong]{fu2015transductive}
Yanwei Fu, Yongxin Yang, Timothy~M Hospedales, Tao Xiang, and Shaogang Gong.
\newblock Transductive multi-class and multi-label zero-shot learning.
\newblock \emph{arXiv preprint arXiv:1503.07884}, 2015.

\bibitem[Gao et~al.(2021)Gao, Fisch, and Chen]{gao2021making}
Tianyu Gao, Adam Fisch, and Danqi Chen.
\newblock Making pre-trained language models better few-shot learners.
\newblock In \emph{Proceedings of the 59th annual meeting of the association for computational linguistics and the 11th international joint conference on natural language processing (volume 1: long papers)}, pp.\  3816--3830, 2021.

\bibitem[Gim et~al.(2024)Gim, Chen, Lee, Sarda, Khandelwal, and Zhong]{gim2024prompt}
In~Gim, Guojun Chen, Seung-seob Lee, Nikhil Sarda, Anurag Khandelwal, and Lin Zhong.
\newblock Prompt cache: Modular attention reuse for low-latency inference.
\newblock \emph{Proceedings of Machine Learning and Systems}, 6:\penalty0 325--338, 2024.

\bibitem[Hu et~al.(2021)Hu, Shen, Wallis, Allen-Zhu, Li, Wang, Wang, and Chen]{hu2021lora}
Edward~J Hu, Yelong Shen, Phillip Wallis, Zeyuan Allen-Zhu, Yuanzhi Li, Shean Wang, Lu~Wang, and Weizhu Chen.
\newblock Lora: Low-rank adaptation of large language models.
\newblock \emph{arXiv preprint arXiv:2106.09685}, 2021.

\bibitem[Huynh \& Elhamifar(2020)Huynh and Elhamifar]{huynh2020shared}
Dat Huynh and Ehsan Elhamifar.
\newblock A shared multi-attention framework for multi-label zero-shot learning.
\newblock In \emph{2020 IEEE/CVF Conference on Computer Vision and Pattern Recognition (CVPR)}, pp.\  8773--8783. IEEE, 2020.

\bibitem[Jia et~al.(2021)Jia, Yang, Xia, Chen, Parekh, Pham, Le, Sung, Li, and Duerig]{jia2021scaling}
Chao Jia, Yinfei Yang, Ye~Xia, Yi-Ting Chen, Zarana Parekh, Hieu Pham, Quoc Le, Yun-Hsuan Sung, Zhen Li, and Tom Duerig.
\newblock Scaling up visual and vision-language representation learning with noisy text supervision.
\newblock In \emph{International conference on machine learning}, pp.\  4904--4916. PMLR, 2021.

\bibitem[Juravsky et~al.(2024)Juravsky, Brown, Ehrlich, Fu, R{\'e}, and Mirhoseini]{juravsky2024hydragen}
Jordan Juravsky, Bradley Brown, Ryan Ehrlich, Daniel~Y Fu, Christopher R{\'e}, and Azalia Mirhoseini.
\newblock Hydragen: High-throughput llm inference with shared prefixes.
\newblock \emph{arXiv preprint arXiv:2402.05099}, 2024.

\bibitem[Lee et~al.(2018)Lee, Fang, Yeh, and Wang]{lee2018multi}
Chung-Wei Lee, Wei Fang, Chih-Kuan Yeh, and Yu-Chiang~Frank Wang.
\newblock Multi-label zero-shot learning with structured knowledge graphs.
\newblock In \emph{2018 IEEE/CVF Conference on Computer Vision and Pattern Recognition}, pp.\  1576--1585. IEEE, 2018.

\bibitem[Li et~al.(2023)Li, Li, Savarese, and Hoi]{li2023blip}
Junnan Li, Dongxu Li, Silvio Savarese, and Steven Hoi.
\newblock Blip-2: Bootstrapping language-image pre-training with frozen image encoders and large language models.
\newblock In \emph{International conference on machine learning}, pp.\  19730--19742. PmLR, 2023.

\bibitem[Lin et~al.(2024)Lin, Chen, Zhang, Li, Li, Yang, Lv, Lin, Liu, and Cai]{lin2024tagclip}
Yuqi Lin, Minghao Chen, Kaipeng Zhang, Hengjia Li, Mingming Li, Zheng Yang, Dongqin Lv, Binbin Lin, Haifeng Liu, and Deng Cai.
\newblock Tagclip: A local-to-global framework to enhance open-vocabulary multi-label classification of clip without training.
\newblock In \emph{Proceedings of the AAAI Conference on Artificial Intelligence}, volume~38, pp.\  3513--3521, 2024.

\bibitem[Liu et~al.(2023)Liu, Li, Wu, and Lee]{liu2023visual}
Haotian Liu, Chunyuan Li, Qingyang Wu, and Yong~Jae Lee.
\newblock Visual instruction tuning.
\newblock \emph{Advances in neural information processing systems}, 36:\penalty0 34892--34916, 2023.

\bibitem[Liu et~al.(2024)Liu, Wen, Liu, Fang, Li, Xu, and Zhang]{liu2024language}
Yicheng Liu, Jie Wen, Chengliang Liu, Xiaozhao Fang, Zuoyong Li, Yong Xu, and Zheng Zhang.
\newblock Language-driven cross-modal classifier for zero-shot multi-label image recognition.
\newblock In \emph{ICML}, pp.\  32173--32183, 2024.

\bibitem[Ma et~al.(2025)Ma, Chochlakis, Pandiyan, Thomason, and Narayanan]{ma2025large}
Marcus Ma, Georgios Chochlakis, Niyantha~Maruthu Pandiyan, Jesse Thomason, and Shrikanth Narayanan.
\newblock Large language models do multi-label classification differently.
\newblock In \emph{Proceedings of the 2025 Conference on Empirical Methods in Natural Language Processing}, pp.\  2472--2495, 2025.

\bibitem[Miller et~al.(2025)Miller, Gangrade, Mishra, Saenko, and Saligrama]{miller2025sparc}
Kevin Miller, Aditya Gangrade, Samarth Mishra, Kate Saenko, and Venkatesh Saligrama.
\newblock Sparc: Score prompting and adaptive fusion for zero-shot multi-label recognition in vision-language models.
\newblock In \emph{2025 IEEE/CVF Conference on Computer Vision and Pattern Recognition (CVPR)}, pp.\  4313--4321. IEEE, 2025.

\bibitem[Radford et~al.(2021)Radford, Kim, Hallacy, Ramesh, Goh, Agarwal, Sastry, Askell, Mishkin, Clark, et~al.]{radford2021learning}
Alec Radford, Jong~Wook Kim, Chris Hallacy, Aditya Ramesh, Gabriel Goh, Sandhini Agarwal, Girish Sastry, Amanda Askell, Pamela Mishkin, Jack Clark, et~al.
\newblock Learning transferable visual models from natural language supervision.
\newblock In \emph{International conference on machine learning}, pp.\  8748--8763. PmLR, 2021.

\bibitem[Schick \& Sch{\"u}tze(2021)Schick and Sch{\"u}tze]{schick2021exploiting}
Timo Schick and Hinrich Sch{\"u}tze.
\newblock Exploiting cloze-questions for few-shot text classification and natural language inference.
\newblock In \emph{Proceedings of the 16th conference of the European chapter of the association for computational linguistics: main volume}, pp.\  255--269, 2021.

\bibitem[Sun et~al.(2022)Sun, Hu, and Saenko]{sun2022dualcoop}
Ximeng Sun, Ping Hu, and Kate Saenko.
\newblock Dualcoop: Fast adaptation to multi-label recognition with limited annotations.
\newblock \emph{Advances in Neural Information Processing Systems}, 35:\penalty0 30569--30582, 2022.

\bibitem[Wang et~al.(2023)Wang, Yang, Gan, Zhang, Zhang, and Sakai]{wang2023zero}
Junjie Wang, Ping Yang, Ruyi Gan, Yuxiang Zhang, Jiaxing Zhang, and Tetsuya Sakai.
\newblock Zero-shot learners for natural language understanding via a unified multiple-choice perspective.
\newblock \emph{IEEE Access}, 11:\penalty0 142829--142845, 2023.

\bibitem[Wang et~al.(2025)Wang, Wan, Gao, and Zeng]{wang2025language}
Shouwen Wang, Qian Wan, Junbin Gao, and Zhigang Zeng.
\newblock Language-driven multi-label zero-shot learning with semantic granularity.
\newblock In \emph{2025 IEEE/CVF International Conference on Computer Vision (ICCV)}, pp.\  1968--1978. IEEE, 2025.

\bibitem[Wen et~al.(2025)Wen, Wang, Chen, Hu, and Chen]{wen2025gmcot}
Xiang Wen, Haobo Wang, Ke~Chen, Tianlei Hu, and Gang Chen.
\newblock Gmcot: a graph-augmented multimodal chain-of-thought reasoning framework for multi-label zero-shot learning.
\newblock \emph{Frontiers of Information Technology \& Electronic Engineering}, 26\penalty0 (12):\penalty0 2623--2637, 2025.

\bibitem[Xie et~al.(2026)Xie, Kou, Li, Niu, and Sugiyama]{xie2026unlocking}
Ming-Kun Xie, Zhiqiang Kou, Zhongnian Li, Gang Niu, and Masashi Sugiyama.
\newblock Unlocking the power of co-occurrence in clip: A dualprompt-driven method for training-free zero-shot multi-label classification.
\newblock In \emph{International Conference on Learning Representations}, volume 2026, pp.\  125344--125357, 2026.

\bibitem[Xuan et~al.(2026)Xuan, Wang, Li, and Tang]{xuan2026zero}
Shiyu Xuan, Dongkai Wang, Zechao Li, and Jinhui Tang.
\newblock Zero-shot hoi detection with mllm-based detector-agnostic interaction recognition.
\newblock \emph{arXiv preprint arXiv:2602.15124}, 2026.

\bibitem[Yang et~al.(2024)Yang, Shang, Wang, Deng, Chen, Cheng, and Wu]{yang2024data}
Shuo Yang, Zirui Shang, Yongqi Wang, Derong Deng, Hongwei Chen, Qiyuan Cheng, and Xinxiao Wu.
\newblock Data-free multi-label image recognition via llm-powered prompt tuning.
\newblock \emph{arXiv preprint arXiv:2403.01209}, 2024.

\bibitem[Yao et~al.(2025)Yao, Chen, Zhang, You, Yuan, Wang, and Lin]{yao2025deft}
Jinwei Yao, Kaiqi Chen, Kexun Zhang, Jiaxuan You, Binhang Yuan, Zeke Wang, and Tao Lin.
\newblock Deft: Decoding with flash tree-attention for efficient tree-structured llm inference.
\newblock In \emph{International Conference on Learning Representations}, volume 2025, pp.\  66657--66688, 2025.

\bibitem[Yao(2025)]{yao2025survey}
Yanyu Yao.
\newblock A survey on multimodal large language models.
\newblock In \emph{Computer Science Undergradaute Conference 2025@ XJTU}, 2025.

\bibitem[Yao et~al.(2026)Yao, Xia, Wang, and Zhuo]{yao2026parallel}
Yuncheng Yao, Yuxuan Xia, Shengjie Wang, and Danyang Zhuo.
\newblock Parallel prefix verification for speculative generation.
\newblock \emph{arXiv preprint arXiv:2605.04263}, 2026.

\bibitem[Zhang et~al.(2016)Zhang, Gong, and Shah]{zhang2016fast}
Yang Zhang, Boqing Gong, and Mubarak Shah.
\newblock Fast zero-shot image tagging.
\newblock In \emph{2016 IEEE Conference on Computer Vision and Pattern Recognition (CVPR)}, pp.\  5985--5994. IEEE, 2016.

\bibitem[Zhao et~al.(2021)Zhao, Wallace, Feng, Klein, and Singh]{zhao2021calibrate}
Zihao Zhao, Eric Wallace, Shi Feng, Dan Klein, and Sameer Singh.
\newblock Calibrate before use: Improving few-shot performance of language models.
\newblock In \emph{International conference on machine learning}, pp.\  12697--12706. Pmlr, 2021.

\bibitem[Zheng et~al.(2024)Zheng, Yin, Xie, Sun, Huang, Yu, Cao, Kozyrakis, Stoica, Gonzalez, et~al.]{zheng2024sglang}
Lianmin Zheng, Liangsheng Yin, Zhiqiang Xie, Chuyue Sun, Jeff Huang, Cody~H Yu, Shiyi Cao, Christos Kozyrakis, Ion Stoica, Joseph~E Gonzalez, et~al.
\newblock Sglang: Efficient execution of structured language model programs.
\newblock \emph{Advances in neural information processing systems}, 37:\penalty0 62557--62583, 2024.

\bibitem[Zheng et~al.(2026)Zheng, Ji, Fang, Zhou, Liu, and Peng]{zheng2026batchllm}
Zhen Zheng, Xin Ji, Taosong Fang, Fanghao Zhou, Chuanjie Liu, and Gang Peng.
\newblock Batchllm: Optimizing large batched llm inference with global prefix sharing and throughput-oriented token batching.
\newblock \emph{Proceedings of Machine Learning and Systems}, 8:\penalty0 1742--1756, 2026.

\end{thebibliography}
\bibliographystyle{iclr2027_conference}

\newpage

\appendix

\section{Reproducibility Details}
\label{app:reproducibility}

\subsection*{AI use statement}

Generative AI tools were used only to assist with the writing of this paper, including language polishing, translation, and improving the clarity and organization of the manuscript. All research-related work, including problem formulation, method development, implementation, experiment design and execution, data analysis, and interpretation of the results, was performed by the authors. The authors reviewed and verified all AI-assisted text and take full responsibility for the content of the paper.

\subsection{Evaluation Protocol}

Predictions are evaluated over the benchmark-specific unseen category
set. We compute AP separately for each category and average the
resulting values to obtain mAP. Top-$k$ evaluation selects the
$k$ highest-scoring candidate categories for each image. We use
$k\in\{1,2\}$ for VOC, $k\in\{3,5\}$ for COCO and NUS-WIDE, and
$k\in\{10,20\}$ for OpenImages.

For the locally reproduced COCO and NUS-WIDE supplementary experiments,
precision and recall are computed from globally accumulated true
positives, with F1 given by their harmonic mean. Specifically,
$P@k=\mathrm{TP}_k/(Nk)$,
$R@k=\mathrm{TP}_k/\sum_{n,c}y_{nc}$, and
$F1@k=2(P@k)(R@k)/(P@k+R@k)$, where $N$ is the number of evaluated
images and $y_{nc}$ is the binary ground-truth annotation restricted
to the evaluated categories.

The supplementary COCO experiments use the same 2,729 images and
17 categories across models and resolutions. The supplementary
NUS-WIDE comparison uses 46,848 images and 81 categories.
Image identifiers, category order, and ground-truth arrays are checked
for consistency before comparing predictions.


\subsection{Input Processing and Query Construction}

In the controlled resolution experiments, each RGB image is resized
directly to $224\times224$, $336\times336$, or $448\times448$ using
bicubic interpolation, without cropping or dynamic tiling.
Each backbone retains its native image normalization.
The same checkpoint is used at all resolutions. For CLIP ViT-L/14,
the spatial positional embeddings of the original 224-resolution
checkpoint are bicubically interpolated, leaving the class-token
embedding unchanged. InternVL uses its native positional
interpolation, while Qwen preserves its native multimodal positional
encoding. Both MLLMs use BF16 for this resolution comparison.

The resolution, efficiency, and qualitative experiments use the same
class-presence query as the main evaluation:
\begin{quote}
\ttfamily
Answer Yes or No.\\
Is the following category visibly present in the image?\\
Category: \{CLASS\}
\end{quote}
where \texttt{\{CLASS\}} is replaced by the candidate category name.
The textual query is incorporated into each backbone's native chat
template. The shared prefix consists of the visual tokens and the
instruction tokens preceding the category-specific content. Each
class-specific suffix retains the tokens required by the corresponding
chat template to reach the answer-prediction position. SPQ blocks
attention between different class-specific suffixes and assigns each
suffix the positional identifiers of its corresponding standalone
query. Class-presence scores are computed from the \texttt{Yes} and
\texttt{No} logits according to Eq.~\ref{eq:presence_score}.


\subsection{Efficiency Measurements}

Efficiency measurements use an NVIDIA A800 GPU with 80 GB of
memory. Models are evaluated sequentially with one image per request.
For the scaling experiment, we select 16 fixed NUS-WIDE images and
nested candidate subsets of 4, 8, 16, 32, 64, and 81 classes.
Each configuration receives two warm-up calls followed by three
repetitions per image, yielding 48 timed observations.

CUDA synchronization is performed around each measurement.
Timing includes image preprocessing, device transfers, model
execution, and output transfer or text decoding, but excludes
checkpoint loading and image decoding from disk.
Static binary-query templates and CLIP text features are prepared
before timing; the Qwen generation path includes processor
tokenization. We report mean latency and PyTorch peak allocated
GPU memory.

Independent binary querying evaluates categories sequentially while reusing the shared visual and instructional prefix through key-value caching. The shared prefix is computed once for each image, and only the category-specific suffix is evaluated separately for each candidate category.
Candidate-list generation uses greedy decoding with autoregressive
KV caching and a limit of 256 new tokens. SPQ uses a dense
class-isolated attention mask and reads all decision positions
jointly. The reported speedups therefore compare SPQ against a shared-prefix-cached independent-querying baseline rather than a naive implementation that recomputes the shared context for every category. SPQ uses a dense class-isolated attention mask and does not assume a specialized sparse-attention kernel.

\subsection{Qualitative Example Selection}

The qualitative examples use the 448-resolution COCO predictions
from all three models. Candidate examples are restricted to
ground-truth-positive categories for which all non-crowd annotated
instances have segmentation areas below $32^2$ pixels in the
original image. We select cases where the target lies outside
CLIP's top three predictions but within the top three predictions
of both MLLMs, and present six examples spanning different categories.
Displayed boxes are ground-truth annotations, not model-generated
localizations. The original images are shown at their native aspect
ratios for inspection.

These examples are intentionally selected to illustrate recognition
differences and are not used to estimate small-object accuracy.
The displayed CLIP scores are cosine similarities, whereas MLLM
scores are two-answer-normalized Yes/No probabilities.

\subsection{LoRA Configuration}

We compare adaptation of the vision component, the language
component, and both components across four backbones on VOC and COCO.
Figure~\ref{fig:lora_ablation} reports changes relative to the
corresponding untuned results in Table~\ref{tab:main_results};
Table~\ref{tab:lora_scope} provides the absolute metrics.

We investigate whether seen-category supervision can further improve
zero-shot transfer while preserving the SPQ inference interface. For each
backbone and dataset, we train three LoRA variants: vision-only,
language-only, and joint vision--language adaptation. All remaining
components, including the vision--language projector or merger, token
embeddings, MLP layers, and language-model head, remain frozen.

Across all experiments, LoRA uses rank $r=8$, scaling parameter
$\alpha=16$, and dropout $0.05$, with no bias adaptation, DoRA, or
RS-LoRA. Models are trained for one epoch using AdamW with a fixed
learning rate of $10^{-4}$, zero weight decay, no learning-rate
scheduler or warm-up, and no gradient accumulation. Training is
performed with BF16 autocast. The batch size is 16 for
Qwen2.5-VL-3B and 8 for Qwen2.5-VL-7B, LLaVA-1.5-7B, and
InternVL3.5-4B.

For each training image, we construct exactly one binary
class-presence question from the seen-category set. We first identify
the seen categories that are present and absent in the image, and
approximately alternate between positive and negative questions
according to the image index. A category is then sampled from the
corresponding positive or negative set using a fixed sampling seed of
2026. Consequently, each image contributes one binary supervision
instance per epoch, with an approximately balanced ratio of positive
and negative questions. We do not use class-frequency reweighting,
focal loss, or a class-balanced sampler.

All models use the same class-presence query as in the training-free
setting:
\begin{quote}
\ttfamily
Answer Yes or No.\\
Is the following category visibly present in the image?\\
Category: \{CLASS\}
\end{quote}
where \texttt{\{CLASS\}} is replaced by a sampled seen-category name.
The query is incorporated into the backbone's native chat template,
and training uses the original causal language-modeling objective.
Tokens corresponding to the image and question are masked from the
loss, while cross-entropy is applied only to the assistant answer
tokens (\textit{Yes} or \textit{No}). No additional classification
head, binary cross-entropy objective, or explicit Yes--No margin loss
is introduced.

All training images are converted to RGB and resized directly to
$224\times224$ using bicubic interpolation, without preserving aspect
ratio, cropping, dynamic tiling, or data augmentation. At inference
time, class-presence scores are obtained from the original
language-model head as
\[
p_c = \sigma\!\left(z_c^{\mathrm{Yes}}-z_c^{\mathrm{No}}\right),
\]
identically to the training-free SPQ setting.

LoRA is applied only to attention projections. For Qwen2.5-VL and
InternVL3.5, the visual attention QKV and output projections and the
language-model query, key, value, and output projections are adapted.
For LLaVA-1.5, LoRA is applied to the query, key, and value projections
of the CLIP vision encoder and to the query, key, value, and output
projections of the language model. Multimodal projectors and visual
merger modules remain frozen.


\section{Additional Recognition Results}
\label{app:additional_results}
\begin{figure}[t]
    \centering
    \includegraphics[width=\linewidth]{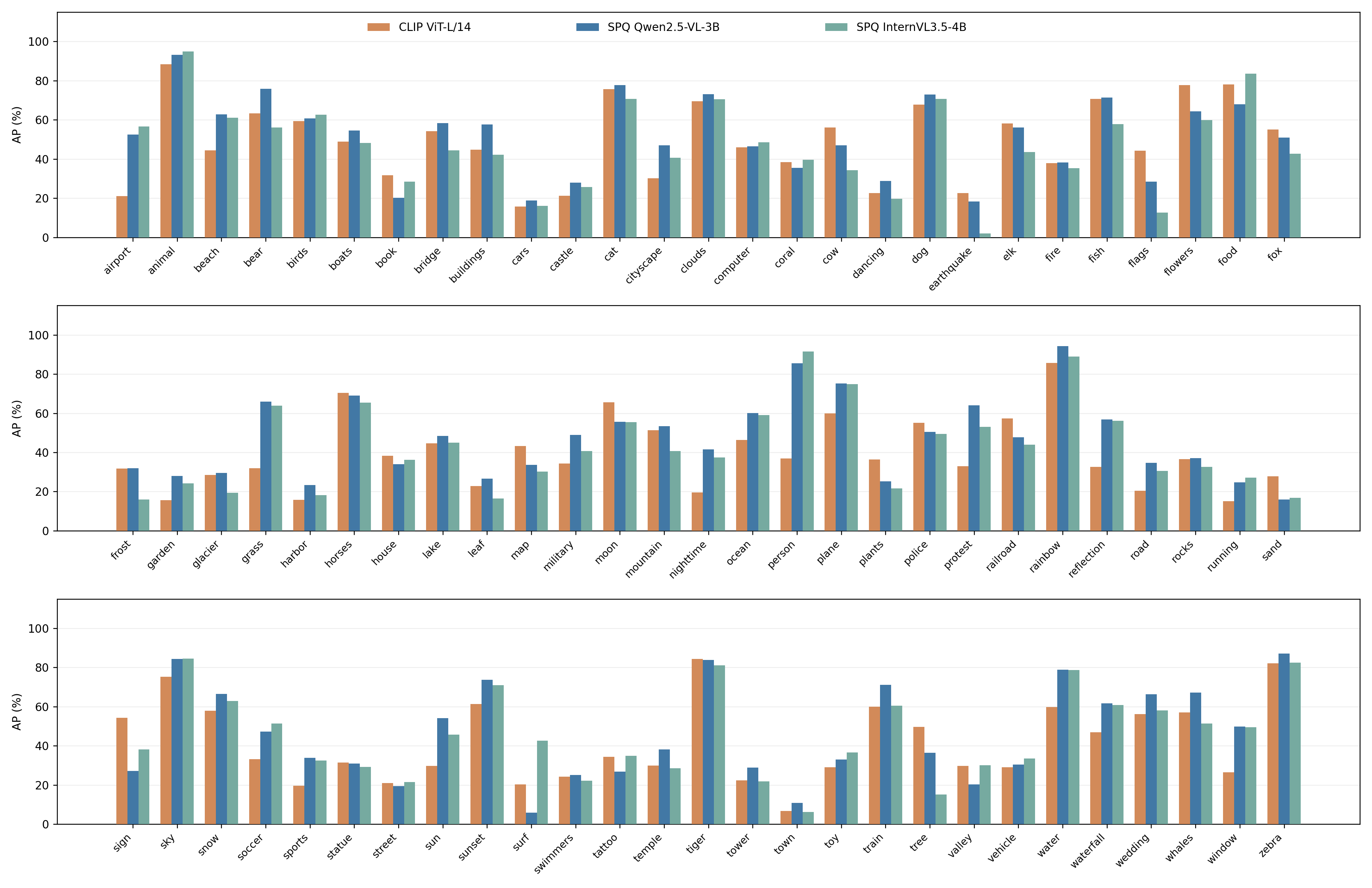}
    \captionsetup{skip=5pt}
    \caption{Per-class AP comparison on NUS.}
    \label{fig:fu1}
\end{figure}
\begin{figure}[t]
    \centering
    \includegraphics[width=\linewidth]{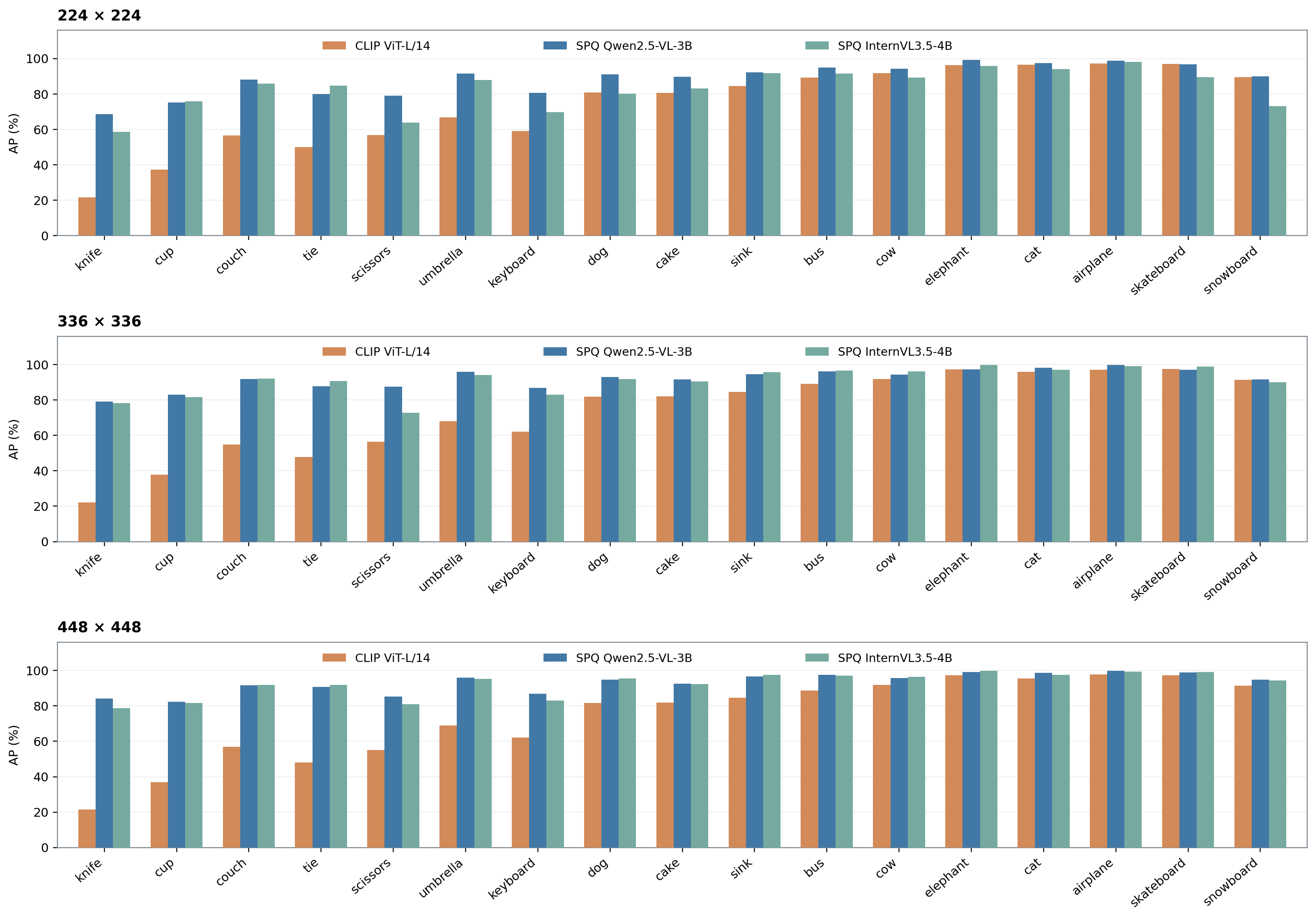}
    \captionsetup{skip=5pt}
    \caption{Per-Class AP Comparison on COCO at Different Input Resolutions.}
    \label{fig:fu2}
\end{figure}

\paragraph{Category-level results on NUS-WIDE.}
Figure~\ref{fig:fu1} reports per-class AP for CLIP ViT-L/14,
Qwen2.5-VL-3B, and InternVL3.5-4B under the supplementary
224-resolution protocol. Their mAP values are 43.62\%, 48.49\%,
and 45.11\%, respectively. Both MLLMs exceed CLIP in aggregate,
but their relative performance varies across categories.
These results complement the main comparison by exposing variation
that is obscured by a single dataset-level average.
This controlled supplementary comparison is reported separately
from the main-table configurations.

\paragraph{Category-level sensitivity to resolution.}
Figure~\ref{fig:fu2} expands the resolution analysis to all
17 COCO categories. The three panels share the same category order
and AP scale, enabling comparisons both across models at a fixed
resolution and across resolutions for a fixed model. Recognition
gaps on categories such as knife, cup, and tie remain visible at
matched resolutions. However, individual categories do not improve
monotonically as resolution increases, even when aggregate mAP
rises. The additional results therefore support persistent
category-dependent differences rather than a uniform benefit
from higher resolution.

\begin{table}[t]
\centering
\caption{Comparison between independent binary querying and SPQ across
different MLLM backbones and datasets. Both methods use identical
inputs, prompts, and Yes/No scoring rules. Results are mAP (\%).}
\label{tab:spq_independent_equivalence}

\setlength{\tabcolsep}{5.5pt}
\renewcommand{\arraystretch}{1.08}

\begin{tabular}{
@{\hspace{6pt}}
llcccc
@{\hspace{6pt}}
}
\hline
\hline
Backbone & Inference & VOC & COCO & NUS-WIDE & OpenImages \\
\hline

\multirow{2}{*}{Qwen2.5-VL-3B}
& Independent & 94.43 & 88.80 & 49.29 & 71.48 \\
& SPQ         & 94.45 & 88.78 & 49.29 & 71.49 \\
\addlinespace[2pt]

\multirow{2}{*}{Qwen2.5-VL-7B}
& Independent & 93.26 & 91.31 & 50.75 & 73.23 \\
& SPQ         & 93.26 & 91.30 & 50.75 & 73.23 \\
\addlinespace[2pt]

\multirow{2}{*}{LLaVA-1.5-7B}
& Independent & 87.56 & 87.38 & 34.60 & 66.96 \\
& SPQ         & 87.56 & 87.38 & 34.60 & 66.97 \\
\addlinespace[2pt]

\multirow{2}{*}{InternVL3.5-4B}
& Independent & 91.30 & 82.55 & 40.30 & 65.96 \\
& SPQ         & 91.30 & 82.54 & 40.30 & 65.96 \\
\hline
\hline
\end{tabular}
\end{table}

\section{Equivalence To Independent Querying} Table~\ref{tab:spq_independent_equivalence} compares SPQ with standalone independent binary querying across four MLLM configurations and four datasets. The two inference strategies produce nearly identical recognition performance: the maximum absolute mAP difference is only 0.02 percentage points, and the mean absolute difference across all 16 model--dataset settings is 0.005 points. These results empirically support that class-isolated attention and aligned positional assignments preserve the behavior of standalone class-wise queries, up to minor implementation-level numerical differences.

\section{Additional Adaptation Results}
\label{app:adaptation_results}
\begin{table*}[t]
\centering
\caption{Effect of different LoRA fine-tuning scopes on VOC and COCO.
We compare adapting both the vision and language components, the vision component only, and the language component only.}
\label{tab:lora_scope}

\setlength{\tabcolsep}{5pt}
\renewcommand{\arraystretch}{1.15}

\resizebox{\textwidth}{!}{%
\begin{tabular}{
@{\hspace{5pt}}
ll
c
ccc
ccc
@{\hspace{5pt}}
}


\specialrule{0.8pt}{0pt}{1.0pt}
\specialrule{0.4pt}{0pt}{3pt}

& & \multicolumn{7}{c}{\textbf{VOC}} \\
\cmidrule(lr){3-9}

Model
& LoRA Scope
& mAP
& \multicolumn{3}{c}{Top-1}
& \multicolumn{3}{c}{Top-2} \\
\cmidrule(lr){4-6}
\cmidrule(lr){7-9}

& & & P & R & F1 & P & R & F1 \\
\midrule

\multirow{3}{*}{Qwen2.5-VL-3B}
& Vision + Text
& 94.805
& 35.097 & 95.390 & 51.314
& 18.376 & 99.890 & 31.042 \\

& Vision Only
& 94.571
& 35.097 & 95.390 & 51.314
& 18.366 & 99.835 & 31.025 \\

& \textbf{Text Only}
& \textbf{94.875}
& \textbf{35.117} & \textbf{95.445} & \textbf{51.343}
& 18.376 & 99.890 & 31.042 \\

\addlinespace[2pt]

\multirow{3}{*}{Qwen2.5-VL-7B}
& \textbf{Vision + Text}
& \textbf{94.642}
& \textbf{34.956} & \textbf{95.005} & \textbf{51.107}
& 18.336 & 99.671 & 30.974 \\

& Vision Only
& 79.579
& 34.612 & 94.072 & 50.605
& 18.316 & 99.561 & 30.940 \\

& Text Only
& 90.876
& 34.855 & 94.731 & 50.960
& 18.336 & 99.671 & 30.974 \\

\addlinespace[2pt]

\multirow{3}{*}{LLaVA-1.5-7B}
& Vision + Text
& 95.215
& 35.279 & 95.884 & 51.580
& \textbf{18.397} & \textbf{100.000} & \textbf{31.076} \\

& Vision Only
& 93.342
& \textbf{35.359} & \textbf{96.103} & \textbf{51.698}
& 18.387 & 99.945 & 31.059 \\

& \textbf{Text Only}
& \textbf{95.386}
& 35.158 & 95.554 & 51.402
& \textbf{18.397} & \textbf{100.000} & \textbf{31.076} \\

\addlinespace[2pt]

\multirow{3}{*}{InternVL3.5-4B}
& \textbf{Vision + Text}
& \textbf{94.119}
& 34.673 & 94.237 & 50.694
& 18.296 & 99.451 & 30.906 \\

& Vision Only
& 90.749
& \textbf{34.713} & \textbf{94.347} & \textbf{50.753}
& 18.215 & 99.012 & 30.769 \\

& Text Only
& 93.154
& 34.552 & 93.908 & 50.517
& \textbf{18.316} & \textbf{99.561} & \textbf{30.940} \\


\midrule
\addlinespace[6pt]

& & \multicolumn{7}{c}{\textbf{COCO}} \\
\cmidrule(lr){3-9}

Model
& LoRA Scope
& mAP
& \multicolumn{3}{c}{Top-3}
& \multicolumn{3}{c}{Top-5} \\
\cmidrule(lr){4-6}
\cmidrule(lr){7-9}

& & & P & R & F1 & P & R & F1 \\
\midrule

\multirow{3}{*}{Qwen2.5-VL-3B}
& Vision + Text
& 92.515
& 38.854 & 96.540 & 55.408
& 23.862 & 98.816 & 38.442 \\

& Vision Only
& 91.961
& 38.683 & 96.115 & 55.165
& 23.818 & 98.634 & 38.371 \\

& \textbf{Text Only}
& \textbf{92.743}
& \textbf{39.184} & \textbf{97.360} & \textbf{55.879}
& \textbf{23.877} & \textbf{98.877} & \textbf{38.465} \\

\addlinespace[2pt]

\multirow{3}{*}{Qwen2.5-VL-7B}
& Vision + Text
& 93.261
& 39.037 & 96.995 & 55.670
& \textbf{23.972} & \textbf{99.272} & \textbf{38.619} \\

& Vision Only
& 92.498
& 38.940 & 96.753 & 55.530
& 23.899 & 98.968 & 38.501 \\

& \textbf{Text Only}
& \textbf{93.524}
& \textbf{39.221} & \textbf{97.451} & \textbf{55.931}
& 23.957 & 99.211 & 38.595 \\

\addlinespace[2pt]

\multirow{3}{*}{LLaVA-1.5-7B}
& Vision + Text
& 91.987
& \textbf{39.123} & \textbf{97.208} & \textbf{55.792}
& \textbf{23.994} & \textbf{99.363} & \textbf{38.654} \\

& Vision Only
& 90.286
& 38.915 & 96.692 & 55.496
& 23.921 & 99.059 & 38.536 \\

& \textbf{Text Only}
& \textbf{92.065}
& 39.050 & 97.026 & 55.687
& 23.921 & 99.059 & 38.536 \\

\addlinespace[2pt]

\multirow{3}{*}{InternVL3.5-4B}
& \textbf{Vision + Text}
& \textbf{90.473}
& \textbf{38.610} & \textbf{95.933} & \textbf{55.060}
& \textbf{23.914} & \textbf{99.029} & \textbf{38.524} \\

& Vision Only
& 88.552
& 38.292 & 95.144 & 54.607
& 23.701 & 98.149 & 38.182 \\

& Text Only
& 88.801
& 38.292 & 95.144 & 54.607
& 23.738 & 98.300 & 38.241 \\

\specialrule{0.4pt}{3pt}{1.0pt}
\specialrule{0.8pt}{0pt}{0pt}

\end{tabular}%
}

\end{table*}

Table~\ref{tab:lora_scope} reports the complete results for all
three LoRA scopes, including top-$k$ precision, recall, and F1.
The rankings of adaptation scopes differ across metrics.
For example, on VOC, language-only adaptation gives LLaVA its
highest mAP of 95.386\%, whereas vision-only adaptation achieves
its highest Top-1 F1 of 51.698\%. On COCO, language-only adaptation
gives Qwen-7B its highest mAP of 93.524\%, while joint adaptation
achieves its highest Top-5 F1 of 38.619\%.

These differences show why adaptation should be evaluated using
both per-class ranking across images and label selection within
images. They also qualify the apparent advantage of language-only
adaptation: it achieves the highest mAP in five of the eight
model--dataset settings, but does not consistently maximize
top-$k$ F1. The full results thus support choosing adaptation
scope according to the backbone and evaluation objective,
using validation data rather than test-set performance.

\section{Additional Verbalizer Analysis}
\label{app:verbalizers}
The best answer pair varies with the backbone and dataset. On VOC, True/False increases Qwen-7B mAP from 93.26 to 94.82, while positive/negative increases LLaVA from 87.50 to 91.09. In contrast, visible/missing and found/missing underperform Yes/No in all eight settings. These observations motivate using a fixed default for comparisons and reporting sensitivity, rather than selecting an answer pair on the test set. They do not identify whether tokenization, pretraining frequency, or instruction alignment causes the differences.

\begin{figure}[t]
    \centering
    \includegraphics[width=\linewidth]{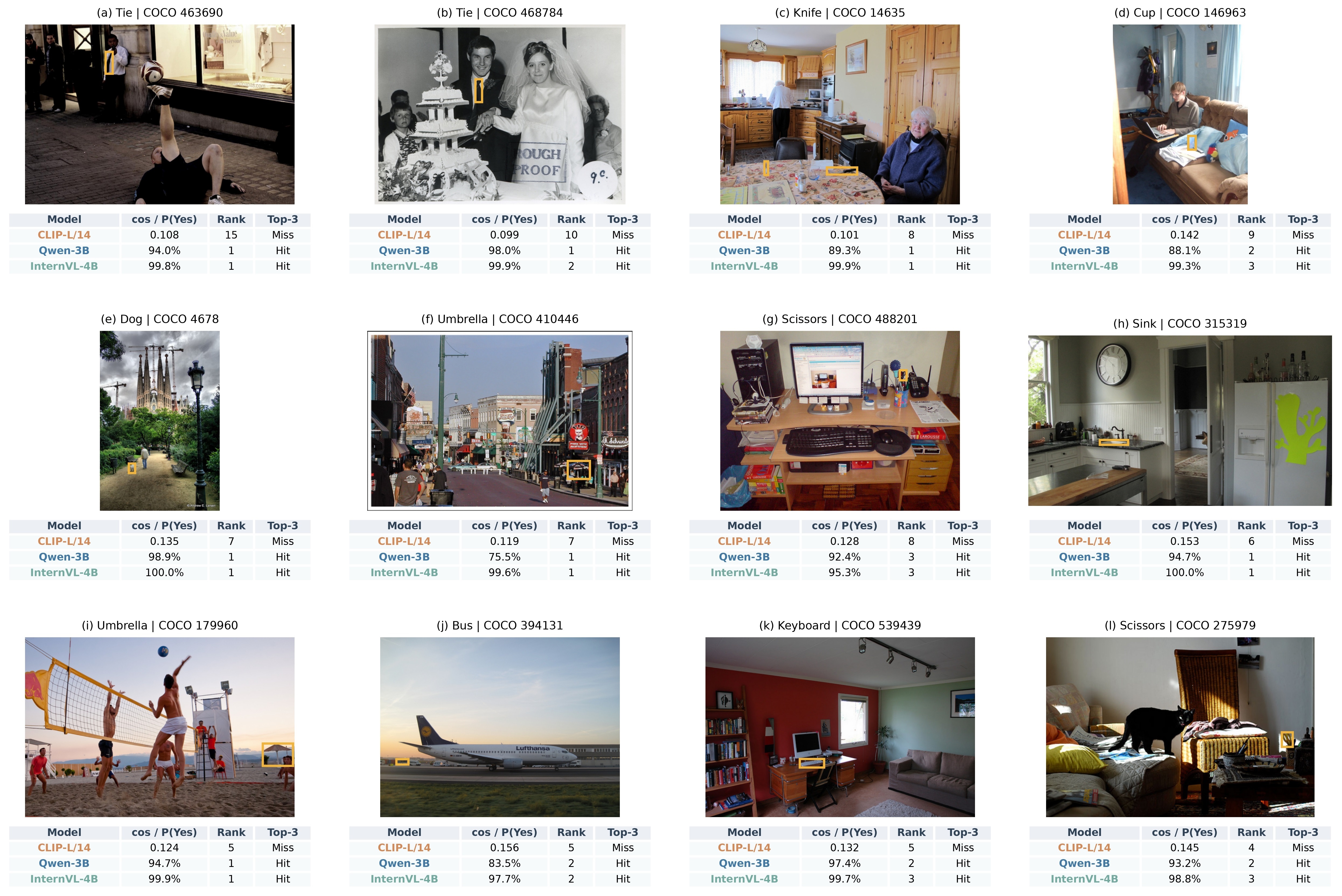}
    \captionsetup{skip=5pt}
    \caption{Additional qualitative examples of small-object recognition on COCO.}
\label{fig:additional_qualitative}
\end{figure}

\paragraph{Additional qualitative examples.}
Figure~\ref{fig:additional_qualitative} presents 12 additional COCO examples spanning nine categories, including small foreground objects and distant background instances. All models receive the same $448\times448$ whole-image input. Both MLLMs rank the highlighted categories within the top three, whereas CLIP ranks them between fourth and fifteenth among the 17 candidates. For example, the tie in panel~(a) ranks fifteenth for CLIP but first for both MLLMs. In panel~(j), both MLLMs retain the distant bus among their top two predictions despite the prominent airplane. Similar differences occur for the scissors amid desktop clutter in panel~(g) and the keyboard in panel~(k).

These cases illustrate how MLLM-based class-presence querying can prioritize annotated objects that global image--text matching ranks lower, across variations in scale, clutter, and scene composition. CLIP cosine similarities and MLLM Yes/No scores are not directly comparable; category ranks and Top-3 inclusion provide the common evaluation criterion. Because the examples are selected to illustrate successful recognition differences, they complement the quantitative results rather than establish a dataset-wide advantage on small objects. Selection details are provided in Appendix~\ref{app:reproducibility}.

\end{document}